\documentclass[conference,letterpaper]{IEEEtran}

\usepackage[letterpaper,
            top=0.75in,
            bottom=1.05in,
            left=0.8in,
            right=0.8in]{geometry}
\usepackage{graphicx}
\usepackage{cite}
\usepackage{amsmath}
\usepackage{booktabs}
\usepackage{eso-pic}

\begin{document}

\AddToShipoutPictureBG*{%
  \AtPageLowerLeft{%
    \put(\LenToUnit{0.8in},\LenToUnit{0.30in}){%
      \parbox[b]{\dimexpr\paperwidth-1.6in\relax}{\footnotesize
      \copyright~2026 IEEE. Personal use of this material is permitted. Permission from IEEE must be obtained for all other uses, in any current or future media, including reprinting/republishing this material for advertising or promotional purposes, creating new collective works, for resale or redistribution to servers or lists, or reuse of any copyrighted component of this work in other works.\\[2pt]
      This is the authors' accepted version of a paper accepted for presentation at IEEE GLOBECOM 2026.}}}}

\title{PAGORAG: Provenance-Aware Graph RAG with Test-Time Adaptation for Telecommunications}

\author{%
\IEEEauthorblockN{Dun Yuan\IEEEauthorrefmark{2},
Di Wu\IEEEauthorrefmark{2}, and
Xue Liu\IEEEauthorrefmark{1}\IEEEauthorrefmark{2}}
\IEEEauthorblockA{\IEEEauthorrefmark{1}\textit{Mohamed bin Zayed University of Artificial Intelligence}, Abu Dhabi, United Arab Emirates\\
\IEEEauthorrefmark{2}\textit{McGill University}, Montreal, Quebec, Canada}
}

\maketitle

\vspace{-0.6em}

\begin{abstract}
Telecommunications applications increasingly rely on question answering (QA) for standards interpretation, troubleshooting, and operational support. In these settings, answers must be correct, attributable, and compliant with disclosure policy. We present Provenance-Aware Graph-Oriented Retrieval-Augmented Generation (PAGORAG), a framework for provenance-grounded QA from telecom corpora. PAGORAG constructs a provenance-rich knowledge graph, retrieves policy-valid query subgraphs with aligned evidence spans, and generates answers traceable to concrete sources. It supports direct answering and dataset construction by packaging questions, answers, citations, graph paths, and difficulty metadata into auditable records. The framework further adopts test-time adaptive reasoning (TTAR), which adjusts reasoning and retrieval depth from uncertainty, predicted evidence coverage, and graph-structure signals without updating model weights. Under a fixed, deterministic, document-disjoint protocol, PAGORAG achieves higher observed answer, attribution, and citation scores than the reported text and graph baselines. Compared with the fixed-budget variant, PAGORAG returns shorter responses with a similar exact-match point estimate.
\end{abstract}


\section{Introduction}
Large language models (LLMs) are increasingly being adopted for telecommunications tasks such as standards interpretation, troubleshooting, network operations, and technical support~\cite{zhou2024large,koudouridis2024evaluation,yuan2025understanding}. However, telecom question answering (QA) faces several coupled requirements: answers must be correct and grounded in fragmented, versioned technical artifacts; each claim must remain traceable to supporting evidence; and restricted knowledge must not be exposed. Provenance, defined as the link between a generated claim and its supporting evidence, is essential when engineers must verify responses against standards, internal manuals, or operational records~\cite{zhou2024trustworthiness}. Governance further constrains the system because telecom knowledge bases may contain internal procedures, vendor material, or sensitive operational content~\cite{cai2023tkg}. Together, these requirements make telecom QA more demanding than open-domain QA.

Retrieving telecom knowledge is difficult with standard text-only pipelines~\cite{bornea2025telco}. Relevant evidence is often scattered across long standards, tables, parameter definitions, procedures, and multiple document releases. Telecom retrieval-augmented generation (RAG) systems improve grounding by conditioning generation on external evidence, but they still rely mainly on chunk-level context. As a result, they can struggle to connect entities, procedures, and release-specific constraints across documents~\cite{yuan2025enhancing}. Graph representations organize entities, relations, and source links for structured context assembly and local-to-global reasoning~\cite{edge2024local}. Their use in telecom remains challenging because dense tables and abbreviations make extraction brittle, entities change across releases, and plausible graph paths may omit evidence required for an answer.

To address these challenges, we propose Provenance-Aware Graph-Oriented Retrieval-Augmented Generation (PAGORAG), a governance-aware framework that builds a provenance-rich graph from telecom sources, retrieves compact query-conditioned subgraphs with supporting spans, and generates answers from structured evidence. PAGORAG supports both answering and auditable QA-record construction. Figure~\ref{fig:pipeline} presents an overview. Each answer is linked to graph paths and source fingerprints; disclosure labels and redaction masks restrict the evidence available for generation. PAGORAG further includes test-time adaptive reasoning (TTAR), which adjusts reasoning depth or initiates focused retrieval according to uncertainty, predicted evidence coverage, and graph structure without changing model weights.

Unlike prior graph-grounded RAG systems that primarily optimize retrieval or context construction, PAGORAG couples policy-valid path--span evidence, release filtering, claim-level validation, and adaptive compute control in one auditable telecom QA pipeline. The technical contribution is this provenance-constrained coupling rather than any component in isolation.

The main contributions are summarized as follows:
\begin{itemize}
    \item We formulate telecom QA as reliable answering and auditable dataset construction under factuality, attribution, efficiency, and governance requirements.
    \item We propose PAGORAG, unifying provenance-rich graph construction, path--span retrieval, evidence-grounded generation, and policy validation.
    \item We introduce TTAR, combining uncertainty, predicted claim coverage, and graph burden to adapt inference without weight updates.
\end{itemize}

Overall, PAGORAG provides an auditable framework for provenance-grounded telecom QA, supporting both reliable answering and governance-aware dataset construction.

\section{Related Work}
Graph-grounded RAG supports structured evidence and query-focused traversal~\cite{edge2024local,zhou2024trustworthiness}. Graph-based RAG (Graph-RAG) organizes corpus-level structure for local-to-global generation; Recursive Abstractive Processing for Tree-Organized Retrieval (RAPTOR) hierarchically summarizes text; RankRAG jointly ranks context and generates answers; and self-reflective RAG (Self-RAG) learns retrieval and critique behavior~\cite{edge2024local,sarthi2024raptor,yu2024rankrag,asai2024self}. Evaluation work further shows that answer correctness and faithful attribution must be measured separately~\cite{friel2024ragbench,ming2024faitheval}.

Telecom studies have begun to combine domain retrieval, knowledge graphs, and routing for standards-centric queries~\cite{yuan2025enhancing,bornea2025telco}. PAGORAG extends this line by treating provenance paths and evidence spans as first-class generation and validation objects. Test-time compute policies allocate inference according to instance difficulty or confidence~\cite{snell2024scaling,han2024token,schuster2022confident}. Our controller specializes this idea to graph-grounded QA, where stopping depends not only on model uncertainty but also on explicit predicted support and graph burden. Research on privacy and disclosure risks in RAG motivates the policy and redaction controls~\cite{zeng2024good}; these controls reduce the opportunity for policy-prohibited disclosure but do not provide a formal privacy guarantee.

\section{Methodology}
\begin{figure*}[!t]
\centering
\includegraphics[width=0.91\textwidth]{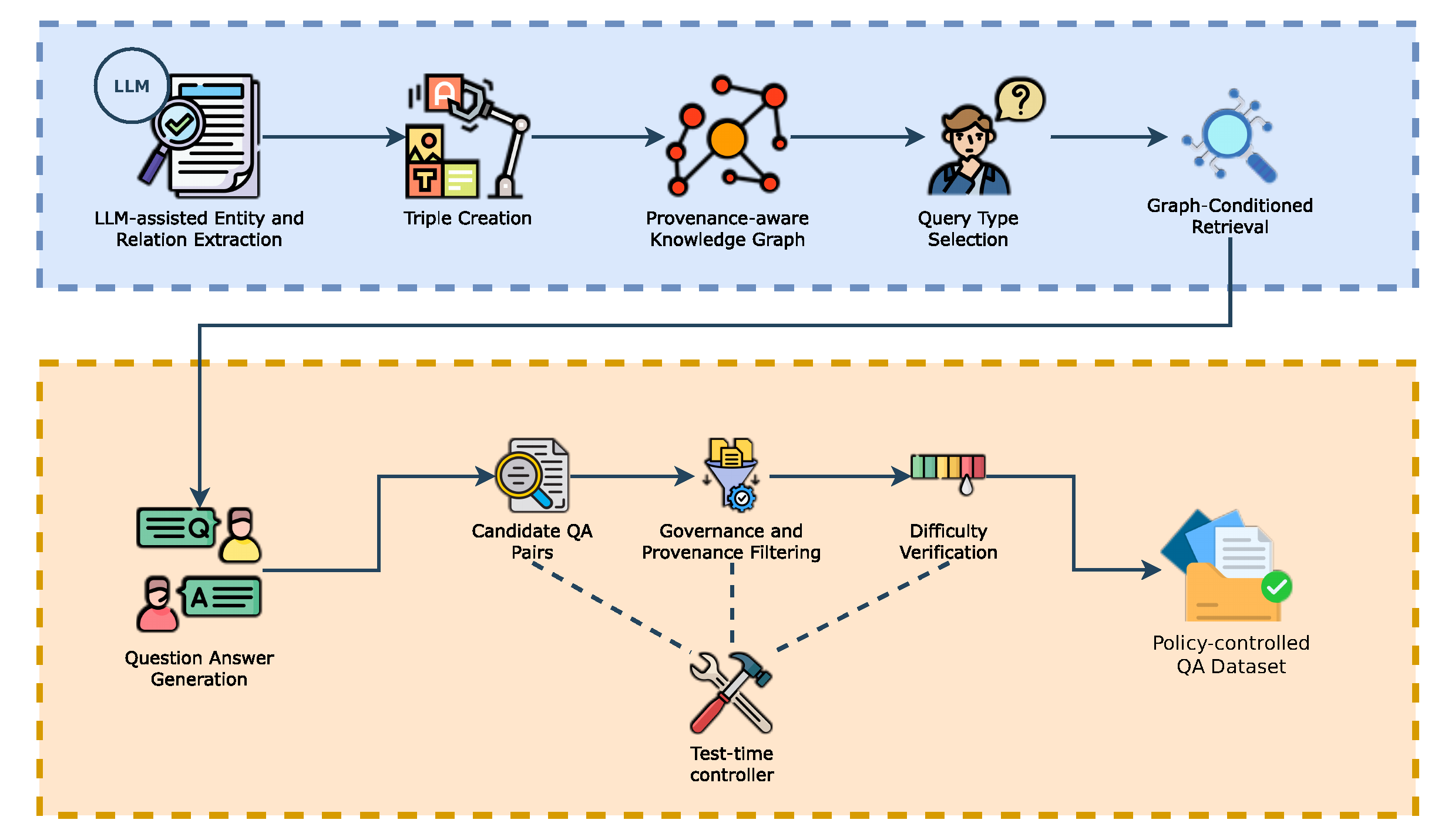}
\caption{PAGORAG workflow. Governance-aware ingestion and schema-guided extraction create a provenance-rich graph. Query-conditioned retrieval binds admissible graph paths to evidence spans; TTAR controls reasoning and focused re-retrieval; validators check claim support and disclosure before a QA record is admitted.}
\label{fig:pipeline}
\end{figure*}

PAGORAG turns telecom documents into provenance-grounded QA records through the workflow in Fig.~\ref{fig:pipeline}. Ingestion preserves document structure, applies disclosure labels and redaction masks, and attaches source fingerprints. A schema-guided extractor constructs a versioned multigraph. At query time, a retriever binds graph paths to source spans, removes redundant evidence, and packs a bounded context. TTAR either halts, continues reasoning, or initiates focused re-retrieval. Post-generation validators check support, attribution behavior, temporal validity, and disclosure policy.

\subsection{Provenance-Rich Graph Construction}
Let the corpus be $\mathcal{D}=\{d_i\}_{i=1}^{N}$, where $N$ is the number of documents. Each document is parsed into source-aligned spans identified by document, section, page, and byte offsets. The graph is a labeled, versioned multigraph $\mathcal{G}=(\mathcal{V},\mathcal{E})$, where $\mathcal{V}$ and $\mathcal{E}$ are its node and directed-edge sets. Nodes represent NetworkFunction, Interface, Procedure, Message, Parameter, Configuration, key performance indicator (KPI), and Release concepts. Relations include \textit{defines}, \textit{composes}, \textit{interacts\_with}, \textit{requires}, \textit{constrains}, \textit{produces}, \textit{consumes}, \textit{equivalent\_to}, and \textit{supersedes}. A triple is
\begin{equation}
z=(h,r,u,\phi),\quad \phi=(\pi,\tau,\gamma),
\label{eq:triple}
\end{equation}
where $h$ and $u$ are endpoint nodes, $r$ is their relation, $\pi$ stores provenance, $\tau$ is release validity, and $\gamma$ contains confidence and governance flags. Two telecom researchers derived the eight entity and nine relation types from training documents and froze the schema and alias inventory before validation. Mentions without a compatible type are retained in audit logs but excluded from typed traversal; 54,381 of 2,514,706 mention candidates (2.16\%) remain unresolved, leaving 2,460,325 resolved mention--provenance links. Dense span retrieval remains available as a missing-type fallback.

We use the 7-billion-parameter Qwen2-Instruct checkpoint (Qwen2-7B-Instruct)~\cite{yang2024qwen2technicalreport} as a two-stage, schema-constrained extractor. The two-shot prompt defines the inventory and requests JavaScript Object Notation (JSON) records containing offsets, types, relation endpoints, release tags, and evidence coordinates; invalid JSON is repaired once deterministically and otherwise quarantined. Stage one detects entity mentions $\hat e=(\text{surface},\text{type},\text{span\_location})$ and stage two predicts relations in the structural neighborhood $\mathcal{N}(s)$ of source span $s$. Candidate triples receive
\begin{equation}
\Gamma(\hat z)=\bigl(p_{\rm ent}(\hat h)p_{\rm ent}(\hat u)p_{\rm rel}(\hat z)\bigr)^{1/3}.
\label{eq:gamma}
\end{equation}
Here, $p_{\rm ent}$ and $p_{\rm rel}$ are normalized entity and relation sequence likelihoods. Their geometric mean is symmetric on that scale and requires support for both endpoints and their relation, so a low component intentionally suppresses a weak triple. Two telecom annotators label 2,400 validation candidates (1,217 accepted; 1,183 rejected), with senior adjudication. A grid over $\theta\in\{0.50,0.55,\ldots,0.75\}$ selects $\theta=0.65$ by maximum triple F1 score, the harmonic mean of precision and recall, subject to precision $\geq0.85$. Table templates retain units, ranges, and defaults.

Canonicalization applies Unicode normalization, identifier-preserving case rules, International System of Units (SI) conversion, release parsing, and a frozen alias dictionary. Merges require compatible types and release intervals plus an alias or specification/interface anchor. Each extracted node or relation stores source coordinates and a hash-based message authentication code (HMAC) using Secure Hash Algorithm 256 (SHA-256), yielding an HMAC-SHA-256 fingerprint over the stable document/version identifier, page, offsets, and normalized redacted span; metadata-only edges store their construction rule and endpoint audit records. Such edges may guide traversal but cannot cover a claim slot or count as evidence without a span-linked relation. Batched offline extraction processed 51.3 million source tokens and 412.6 million total input/output model tokens in 18.7 A100 graphics processing unit (GPU) hours; original documents and the HMAC key remain in an access-controlled audit store.

\subsection{Query-Conditioned Retrieval and Generation}
Before retrieval, Qwen2-7B-Instruct with greedy decoding constructs and freezes inference-time claim slots $\widehat{\mathcal S}(q)$ solely from the query and an explicitly stated target release; if none is stated, the field is unset rather than filled from an annotation label. The planner receives no evidence, canonical answer, gold claim, or gold provenance. Let $\mathcal A_t$ be the path--span pairs selected by controller iteration $t$. We set $a_t(\hat s)=1$ if and only if a pair passes release, disclosure, and type checks, obtains a frozen DeBERTa-v3-large natural language inference (NLI) span-to-slot entailment score of at least $0.75$, and is exactly compatible on required numbers and units. Online predicted support coverage is
\begin{equation}
C_t^{\rm on}=\frac{\sum_{\hat s\in\widehat{\mathcal S}}a_t(\hat s)}
{\max(1,|\widehat{\mathcal S}|)}.
\label{eq:online_coverage}
\end{equation}
Thus an empty predicted plan has zero, rather than vacuous, coverage.

PAGORAG ranks at most 40 candidate path--span bundles of up to $H=3$ hops, where $H$ is the maximum hop count, retains at most five, and packs at most $B=4096$ Qwen2 tokens, where $B$ is the evidence-token budget. Its frozen score combines normalized query--span cosine from the Beijing Academy of Artificial Intelligence (BAAI) General Embedding (BGE) model (weight $0.5$), marginal coverage gain (weight $0.3$), and mean triple confidence (weight $0.2$). Greedy selection stops at the coverage target $\eta=0.85$ or the budget; a deletion pass removes redundant paths. Let $\mathcal P_t$ denote the selected path set at iteration $t$. Relative to the frozen plan and budgets, $\mathcal P_t$ is coverage-sufficient and one-deletion-minimal only if
\begin{equation}
C^{\rm on}(\mathcal P_t)\geq\eta,\quad
C^{\rm on}(\mathcal P_t\!\setminus\!\{p\})<\eta\ \ \forall p\in\mathcal P_t.
\label{eq:deletion_minimal}
\end{equation}
It is not claimed to be a globally minimal subgraph. If coverage is incomplete, focused retrieval obtains up to 20 new candidates and repacks the same 4096-token budget by replacing the lowest marginal-coverage bundles; after two unsuccessful rounds, the controller abstains.

Before embedding and indexing, rules replace personal names, e-mail and Internet Protocol (IP) addresses, International Mobile Subscriber Identity (IMSI) and International Mobile Equipment Identity (IMEI) values, subscriber/device identifiers, site names, ticket identifiers, and restricted vendor strings with typed placeholders. Query-time clearance and release filters run before packing, and the same policy scans final answers and citations. Non-public spans are manually checked before release; exported records contain placeholders and opaque fingerprints, not raw restricted text.

\subsection{Test-Time Adaptive Reasoning}
At controller iteration $t$, TTAR computes an interpretable insufficiency score
\begin{equation}
R_t=w_UU_t+w_C(1-C_t^{\rm on})+w_GG_t,
\label{eq:risk}
\end{equation}
where $w_U,w_C,w_G\geq0$ and $w_U+w_C+w_G=1$. $U_t$ equally weights mean entropy over the latest 16 non-citation tokens, clipped and scaled from the validation range $[0.5,4.5]$ nats, and disagreement among four 96-token rollouts sampled at temperature 0.7 and top-$p$ 0.9 with seeds $\{13,29,47,71\}$. Rollouts are clustered at cosine similarity 0.85, and disagreement is $\frac{4}{3}(1-n_{\max}/4)$, where $n_{\max}$ is the largest rollout-cluster size. Graph burden is
\begin{equation}
G_t=\tfrac{1}{2}(\widetilde L_t+\widetilde D_t),
\label{eq:graphburden}
\end{equation}
where $L_t$ is the mean selected-path hops, scaled from $[1,3]$, and $D_t$ is the fraction of selected pairs with an active release, temporal, or disclosure constraint, scaled from $[0,0.5]$; both are clipped to $[0,1]$. Validation search over 0.1-step simplex weights and $\tau_R\in\{0.25,0.30,\ldots,0.45\}$ selects $(w_U,w_C,w_G)=(0.4,0.4,0.2)$ and $\tau_R=0.35$ by maximum attribution F1 subject to exact match (EM) being within 0.5 points of the best configuration and zero policy violations. This bounded monotone scalarization is interpretable, but is neither a calibrated probability nor an optimal-stopping solution.

One controller iteration observes the signals and chooses retrieve, refine, or halt; it is not a decoded token. TTAR halts only if $R_t\leq0.35$, $C_t^{\rm on}\geq0.85$, and hard validators pass. Incomplete coverage triggers focused retrieval; otherwise high $R_t$ triggers answer refinement. Limits are 12 iterations, two retrieval rounds, and 256 final-answer tokens; exhaustion without support yields abstention. Gold test claims, answers, and fingerprints are never loaded online.

\subsection{Claim and Policy Validation}
During inference, Qwen2-7B-Instruct greedily decomposes the provisional answer into atomic factual clauses. A clause passes only when an attached admissible span obtains a frozen NLI support score of at least 0.75 and passes numeric, release, and policy checks. Failure triggers focused retrieval, one regeneration, or abstention. Required gold claims and fingerprints are not loaded by this validator. The frozen verifier is the DeBERTa-v3-large NLI checkpoint trained on multiple general-domain and adversarial NLI corpora: equivalence is the minimum bidirectional entailment probability, while evidence support is span-to-clause entailment. Rollout clustering uses normalized BGE-base-en-v1.5 embeddings.

After answers and citations are frozen, the offline evaluator admits a clause--gold-claim edge only when semantic equivalence is at least 0.80 and an attached citation both entails the clause at 0.80 (contradiction $<0.20$) and belongs exactly to an accepted fingerprint-equivalence class. Alternative sufficient spans form one frozen class, credited once by its first exact member. Maximum one-to-one matching prevents duplicate credit. Per-item attribution precision divides matches by emitted factual clauses, recall divides by required gold claims, and F1 is then macro-averaged. Reported clause support uses the offline 0.80/0.20 entailment rule without requiring a gold fingerprint; the online controller instead uses 0.75. Gold-linked citation precision is the fraction of distinct final citations supporting a matched gold claim. Every retained item has an answer, required claim, and evidence class. No clauses yields zero attribution/support; no citations also yields zero citation precision; abstention scores zero for EM/F1. No offline aggregate is returned to generation.

For an online attribution diagnostic, each cited span is masked in turn, and the claim is regenerated with the same prompt; persistence at semantic similarity 0.80 without alternative support is flagged as potentially non-causal. Masking matched irrelevant spans separately tests context stability. These diagnostics are not formal causal guarantees. Disclosure, unit, release-window, and graph-integrity checks run before an accepted record stores the answer, paths, minimal fingerprints, difficulty, and metadata.

\section{Results}
\subsection{Experimental Setup}
We froze the corpus on March 31, 2025. It contains 1,146 public documents (958 3rd Generation Partnership Project (3GPP) Release 15--18 artifacts dated June 2018--December 2024 and 188 Open Radio Access Network (O-RAN) specifications dated March 2019--February 2025), 182 de-identified internal artifacts, and 136 authorized vendor/laboratory documents dated January 2021--March 2025. Table~\ref{tab:data_stats} summarizes the parsed corpus, graph, and gold records. Public standards were obtained through official access channels for research evaluation without redistribution; internal material was processed under project authorization, and vendor/laboratory material was public or covered by written research-use permission.

\begin{table}[!b]
\centering
\caption{Corpus, graph, and annotation statistics. Qwen2 tokens use the generator tokenizer.}
\label{tab:data_stats}
\footnotesize
\setlength{\tabcolsep}{4pt}
\begin{tabular}{lr}
\toprule
Item & Count \\
\midrule
Documents (public/internal/vendor) & 1,146/182/136 \\
Pages / Qwen2 tokens & 88,112/51,271,701 \\
Parsed evidence spans & 677,000 \\
Graph nodes / directed edges & 386,214/1,128,642 \\
Direct span-linked / metadata-only edges & 1,062,887/65,755 \\
QA train/validation/test & 4,400/1,000/1,000 \\
Gold claims train/validation/test & 13,922/3,183/3,276 \\
Fingerprints train/validation/test & 12,944/2,894/2,904 \\
Claim--fingerprint links (total) & 27,506 \\
\bottomrule
\end{tabular}
\end{table}

Before QA construction, normalized SHA-256 exact matches and 5-gram min-wise hashing (MinHash) near matches with Jaccard similarity at least 0.85 were grouped into 573 source families; all versions of one specification remain together. The 401/86/86 family split contains 1,025/218/221 documents and 4,400/1,000/1,000 QA records for train/validation/test. Extraction and canonicalization run independently per split with the train-frozen alias inventory; reported graph counts sum to three non-merging graphs. At test time, only question text and an explicitly requested release are passed online. Canonical answers, claims, fingerprints, and annotation-only release labels remain unavailable until offline scoring; no test label is used for tuning, selection, or adaptation.

Frozen deterministic templates propose candidates from admissible evidence clusters within each split. Four annotators---three telecom researchers and one natural language processing (NLP)/RAG researcher---screened 7,680 candidates and wrote answers directly from sources without viewing any evaluated-system answer; 6,400 were retained. Every record received a second check and senior telecom adjudication. A stratified 1,536-candidate subset was independently re-annotated from scratch before adjudication: Cohen's $\kappa$ was 0.86 for answerability and 0.92 for release labels; maximum one-to-one claim F1 was 0.91 and conditional span-token F1 was 0.89. De-identification preceded indexing, and every non-public span exported in a retained record was manually checked.

All methods use Qwen2-7B-Instruct~\cite{yang2024qwen2technicalreport} in the 16-bit brain floating-point format (BF16) with an 8,192-token context, at most 4,096 evidence tokens, greedy final-answer decoding, and at most 256 new tokens. Documents are segmented into 512-token units with 64-token overlap without splitting tables or requirement blocks. Dense text RAG (Text-RAG) uses BGE-base-en-v1.5 to obtain 50 candidates; reranked RAG (ReRank-RAG) uses BGE-reranker-base and retains five. The Okapi Best Matching 25 RAG baseline (BM25-RAG) uses $k_1=0.9,b=0.4$; RAPTOR uses up to three hierarchy levels; Graph-RAG uses local-to-global retrieval without PAGORAG's predicted-slot selection, one-deletion pass, or TTAR. All methods retain the common release, disclosure, and output-policy filters. RAPTOR summaries and Graph-RAG community reports are mapped to their ordered, deduplicated leaf-span fingerprints before scoring and context packing. All baselines share the generator, answer prompt, evidence budget, top-five context limit, and decoding; LLM-only receives \texttt{EVIDENCE=NONE}, answers from model parameters, and emits no citations. Online answering runs at a batch size of 1 on a single A100 GPU with 80 gigabytes of memory and a 32-core EPYC host with 256 gigabytes of random-access memory (RAM), using PyTorch 2.3.1, Transformers 4.43.3, SentenceTransformers 3.0.1, Facebook Artificial Intelligence Similarity Search (FAISS) 1.8.0, and Pyserini 0.25.0. ReRank-RAG denotes this cross-encoder pipeline and is distinct from RankRAG.

We report exact match (EM) and answer F1. Normalization applies Unicode Normalization Form for compatibility decomposition followed by canonical composition (NFKC), lowercasing, citation-tag/article/nonsemantic-punctuation removal, and whitespace collapse while preserving signed numbers, decimals, units, and specification identifiers; answer F1 is macro token-multiset F1. Retrieval uses each pre-packing list of at least ten bundles. Exact membership hits one frozen evidence-equivalence class once; recall at rank five (Recall@5) is the fraction of gold classes hit, normalized discounted cumulative gain at rank 10 (NDCG@10) gives binary gain to the first class hit, and both are macro-averaged. No evidence scores zero, and only the final top five are packed. Tables~\ref{tab:qa_main}--\ref{tab:ablation} report one deterministic final-decoding configuration and one frozen rollout schedule. Baselines are LLM-only, BM25-RAG, dense Text-RAG, ReRank-RAG, RAPTOR~\cite{sarthi2024raptor}, and Graph-RAG~\cite{edge2024local}.

\subsection{Answer Quality and Attribution}

\begin{table}[!t]
\centering
\caption{Question-answering (QA) results on the document-disjoint split. Exact match (EM) and answer F1 (Ans. F1) are percentages; attribution F1 (Attr. F1) and clause support (Cl. Sup.) are in $[0,1]$. Offline aggregates are not fed to TTAR.}
\label{tab:qa_main}
\footnotesize
\setlength{\tabcolsep}{3.6pt}
\begin{tabular}{lcccc}
\toprule
Method & EM & Ans. F1 & Attr. F1 & Cl. Sup. \\
\midrule
LLM-only & 52.6 & 65.4 & 0.00 & 0.00 \\
BM25-RAG & 60.3 & 72.1 & 0.68 & 0.66 \\
Text-RAG & 66.8 & 77.9 & 0.74 & 0.72 \\
ReRank-RAG & 69.1 & 79.8 & 0.77 & 0.76 \\
RAPTOR & 70.2 & 80.6 & 0.78 & 0.77 \\
Graph-RAG & 73.4 & 83.0 & 0.83 & 0.82 \\
PAGORAG & \textbf{78.6} & \textbf{87.1} & \textbf{0.89} & \textbf{0.88} \\
\bottomrule
\end{tabular}
\end{table}

In the reported fixed-configuration run in Table~\ref{tab:qa_main}, PAGORAG obtains 78.6 EM and 0.89 attribution F1, versus 73.4 and 0.83 for Graph-RAG. It also has the highest answer F1 and clause-support rate among the evaluated systems. Because the table reports one run on a private mixed corpus, these differences are descriptive and do not establish statistical significance or cross-corpus generalization.

\subsection{Retrieval and TTAR}

\begin{table}[!t]
\centering
\caption{Retrieval results. Recall at rank five (Recall@5) and normalized discounted cumulative gain at rank 10 (NDCG@10) score frozen gold evidence classes; gold-linked citation precision (Gold Cit. P.) scores distinct final citations.}
\label{tab:retrieval}
\footnotesize
\setlength{\tabcolsep}{5.5pt}
\begin{tabular}{lccc}
\toprule
Method & Recall@5 & NDCG@10 & Gold Cit. P. \\
\midrule
Text-RAG & 0.74 & 0.62 & 0.82 \\
ReRank-RAG & 0.77 & 0.66 & 0.85 \\
Graph-RAG & 0.83 & 0.71 & 0.90 \\
PAGORAG & \textbf{0.88} & \textbf{0.77} & \textbf{0.92} \\
\bottomrule
\end{tabular}
\end{table}

\begin{table}[!t]
\centering
\caption{Component ablation. Exact match (EM) is a percentage; attribution F1 (Attr. F1) is in $[0,1]$; output token count only counts the single returned response.}
\label{tab:ablation}
\footnotesize
\setlength{\tabcolsep}{4.2pt}
\begin{tabular}{lccc}
\toprule
Variant & EM & Attr. F1 & Output tokens \\
\midrule
PAGORAG & \textbf{78.6} & \textbf{0.89} & 121.6 \\
Fixed budget & 78.1 & 0.88 & 169.2 \\
No validators & 77.5 & 0.82 & 122.9 \\
No graph retrieval & 72.4 & 0.79 & 170.5 \\
No uncertainty term & 77.3 & 0.88 & 115.4 \\
No coverage term & 75.8 & 0.84 & 109.8 \\
No graph-burden term & 77.9 & 0.88 & 118.7 \\
\bottomrule
\end{tabular}
\end{table}
In Table~\ref{tab:retrieval}, PAGORAG obtains 0.92 gold-linked citation precision and 0.88 Recall@5, compared with 0.90 and 0.83 for Graph-RAG. Output tokens are the macro mean generator-tokenizer identifiers in the single returned response, including citations and explicit abstention text. They exclude prompt/special tokens, auxiliary rollouts, intermediate or discarded refinements, counterfactual diagnostics, and retrieval work; they measure neither all-in compute nor latency.

Table~\ref{tab:ablation} reports component ablations. Fixed budget performs initial retrieval once, executes exactly 12 answer-refinement cycles, disables adaptive halting/re-retrieval, and retains final validators and exhaustion abstention. No validators disable post-generation clause/policy rejection and validator-triggered regeneration/abstention, but retain coverage retrieval and exhaustion abstention. Without graph retrieval, each dense span is one hop for $L_t$, while $D_t$ uses the same metadata. Signal ablations remove only the named term from $R_t$ and renormalize weights; the coverage gate, hard validators, and budgets remain. Among the three controller-signal ablations, removing the coverage term produces the largest EM decrease.

\subsection{Limitations}
PAGORAG depends on extraction and graph quality: schema blind spots, incorrect canonicalization, or stale release metadata can remove valid evidence or introduce unsupported paths before generation. Its validation-selected TTAR rule may require retuning for a new corpus, generator, or policy regime; the scalar score guarantees neither calibrated difficulty nor optimal compute allocation. A document-disjoint split prevents exact document reuse but cannot exclude semantic overlap among related specifications, releases, or vendor descriptions. Results are point estimates from one open-weight 7-billion-parameter generator and one fixed configuration; repeated-run uncertainty, statistical significance, cross-model robustness, and cross-corpus generalization are not established. Output-token counts exclude auxiliary rollouts and re-retrieval, so all-in compute and latency remain unmeasured. Private material constrains independent reproduction, and disclosure protection relies on correct labels, masks, and policy configuration; fingerprints support audit but are not a formal privacy guarantee.

\section{Conclusion}
PAGORAG couples provenance-constrained graph retrieval, claim-level validation, disclosure controls, and test-time adaptive reasoning for telecom QA. On the evaluated document-disjoint split, it obtains higher answer-quality and attribution point estimates than the reported text and graph baselines. In the fixed-budget ablation, the TTAR configuration has a shorter mean generated answer and a similar EM point estimate, although auxiliary computation is excluded and no end-to-end efficiency claim follows. These findings motivate the integration subject to the corpus, implementation, and evaluation limitations above. Future work will measure all-in compute and latency, test additional generators and corpora, and improve extraction under schema and release drift.

\newpage
\bibliographystyle{IEEEtran}
\bibliography{camera_ready}

@article{zhou2024large,
  author={Zhou, Hao and Hu, Chengming and Yuan, Ye and Cui, Yufei and Jin, Yili and Chen, Can and Wu, Haolun and Yuan, Dun and Jiang, Li and Wu, Di and others},
  title={Large Language Model ({LLM}) for Telecommunications: A Comprehensive Survey on Principles, Key Techniques, and Opportunities},
  journal={IEEE Communications Surveys \& Tutorials},
  volume={27},
  number={3},
  pages={1955--2005},
  month={June},
  year={2025},
  doi={10.1109/COMST.2024.3465447}
}

@article{koudouridis2024evaluation,
  author={Koudouridis, Georgios P. and Shalmashi, Serveh and Moosavi, Reza},
  title={An Evaluation Survey of Knowledge-Based Approaches in Telecommunication Applications},
  journal={Telecom},
  volume={5},
  number={1},
  pages={98--121},
  year={2024},
  doi={10.3390/telecom5010006}
}

@inproceedings{yuan2025understanding,
  author={Yuan, Ye and Wu, Haolun and Zhou, Hao and Liu, Xue and Chen, Hao and Xin, Yan and Zhang, Jianzhong Charlie},
  title={Understanding {6G} through Language Models: A Case Study on {LLM}-aided Structured Entity Extraction in Telecom Domain},
  booktitle={Proc. IEEE Global Communications Conference (GLOBECOM)},
  pages={3879--3884},
  year={2025},
  doi={10.1109/GLOBECOM59602.2025.11432058}
}

@article{zhou2024trustworthiness,
  author={Zhou, Yujia and Zhang, Wenbo and Shao, Jingying and Liu, Yan and Li, Xiaoxi and Jin, Jiajie and Qian, Hongjin and Liu, Zheng and Li, Chaozhuo and Zhang, Jason Chen and Dou, Zhicheng and Yu, Philip S. and Mao, Jiaxin},
  title={Trustworthiness in Retrieval-Augmented Generation Systems: A Survey},
  journal={arXiv preprint arXiv:2409.10102v2},
  year={2026},
  doi={10.48550/arXiv.2409.10102}
}

@article{cai2023tkg,
  author={Cai, Haoran and Wu, Sijie},
  title={{TKG}: Telecom Knowledge Governance Framework for {LLM} Application},
  journal={Research Square preprint},
  year={2023},
  doi={10.21203/rs.3.rs-3252192/v1}
}

@inproceedings{yuan2025enhancing,
  author={Yuan, Dun and Zhou, Hao and Wu, Di and Liu, Xue and Chen, Hao and Xin, Yan and Zhang, Jianzhong Charlie},
  title={Enhancing Large Language Models ({LLMs}) for Telecommunications using Knowledge Graphs and Retrieval-Augmented Generation},
  booktitle={Proc. IEEE International Conference on Communications Workshops (ICC Workshops)},
  pages={486--491},
  year={2025},
  doi={10.1109/ICCWorkshops67674.2025.11162336}
}

@article{bornea2025telco,
  author={Bornea, Andrei-Laurentiu and Ayed, Fadhel and De Domenico, Antonio and Piovesan, Nicola and Si Salem, Tareq and Maatouk, Ali},
  title={{Telco-oRAG}: Optimizing Retrieval-Augmented Generation for Telecom Queries via Hybrid Retrieval and Neural Routing},
  journal={IEEE Journal on Selected Areas in Communications},
  volume={44},
  pages={2334--2347},
  year={2026},
  doi={10.1109/JSAC.2025.3641573}
}

@article{edge2024local,
  author={Edge, Darren and Trinh, Ha and Cheng, Newman and Bradley, Joshua and Chao, Alex and Mody, Apurva and Truitt, Steven and Metropolitansky, Dasha and Ness, Robert Osazuwa and Larson, Jonathan},
  title={From Local to Global: A {Graph RAG} Approach to Query-Focused Summarization},
  journal={arXiv preprint arXiv:2404.16130},
  year={2024},
  doi={10.48550/arXiv.2404.16130}
}

@inproceedings{sarthi2024raptor,
  author={Sarthi, Parth and Abdullah, Salman and Tuli, Aditi and Khanna, Shubh and Goldie, Anna and Manning, Christopher D.},
  title={{RAPTOR}: Recursive Abstractive Processing for Tree-Organized Retrieval},
  booktitle={Proc. International Conference on Learning Representations (ICLR)},
  year={2024}
}

@inproceedings{yu2024rankrag,
  author={Yu, Yue and Ping, Wei and Liu, Zihan and Wang, Boxin and You, Jiaxuan and Zhang, Chao and Shoeybi, Mohammad and Catanzaro, Bryan},
  title={{RankRAG}: Unifying Context Ranking with Retrieval-Augmented Generation in {LLMs}},
  booktitle={Advances in Neural Information Processing Systems},
  volume={37},
  pages={121156--121184},
  year={2024},
  doi={10.52202/079017-3850}
}

@inproceedings{asai2024self,
  author={Asai, Akari and Wu, Zeqiu and Wang, Yizhong and Sil, Avirup and Hajishirzi, Hannaneh},
  title={{Self-RAG}: Learning to Retrieve, Generate, and Critique through Self-Reflection},
  booktitle={Proc. International Conference on Learning Representations (ICLR)},
  year={2024}
}

@article{friel2024ragbench,
  author={Friel, Robert and Belyi, Masha and Sanyal, Atindriyo},
  title={{RAGBench}: Explainable Benchmark for Retrieval-Augmented Generation Systems},
  journal={arXiv preprint arXiv:2407.11005},
  year={2024},
  doi={10.48550/arXiv.2407.11005}
}

@inproceedings{ming2024faitheval,
  author={Ming, Yifei and Purushwalkam, Senthil and Pandit, Shrey and Ke, Zixuan and Nguyen, Xuan-Phi and Xiong, Caiming and Joty, Shafiq},
  title={{FaithEval}: Can Your Language Model Stay Faithful to Context, Even If ``The Moon is Made of Marshmallows''?},
  booktitle={Proc. International Conference on Learning Representations (ICLR)},
  year={2025}
}

@inproceedings{snell2024scaling,
  author={Snell, Charlie Victor and Lee, Jaehoon and Xu, Kelvin and Kumar, Aviral},
  title={Scaling {LLM} Test-Time Compute Optimally Can Be More Effective than Scaling Parameters for Reasoning},
  booktitle={Proc. International Conference on Learning Representations (ICLR)},
  year={2025}
}

@inproceedings{han2024token,
  author={Han, Tingxu and Wang, Zhenting and Fang, Chunrong and Zhao, Shiyu and Ma, Shiqing and Chen, Zhenyu},
  title={Token-Budget-Aware {LLM} Reasoning},
  booktitle={Findings of the Association for Computational Linguistics: ACL 2025},
  pages={24842--24855},
  year={2025},
  doi={10.18653/v1/2025.findings-acl.1274}
}

@inproceedings{schuster2022confident,
  author={Schuster, Tal and Fisch, Adam and Gupta, Jai and Dehghani, Mostafa and Bahri, Dara and Tran, Vinh and Tay, Yi and Metzler, Donald},
  title={Confident Adaptive Language Modeling},
  booktitle={Advances in Neural Information Processing Systems},
  volume={35},
  pages={17456--17472},
  year={2022},
  doi={10.52202/068431-1269}
}

@inproceedings{zeng2024good,
  author={Zeng, Shenglai and Zhang, Jiankun and He, Pengfei and Xing, Yue and Liu, Yiding and Xu, Han and Ren, Jie and Wang, Shuaiqiang and Yin, Dawei and Chang, Yi and others},
  title={The Good and The Bad: Exploring Privacy Issues in Retrieval-Augmented Generation ({RAG})},
  booktitle={Findings of the Association for Computational Linguistics: ACL 2024},
  pages={4505--4524},
  year={2024},
  doi={10.18653/v1/2024.findings-acl.267}
}

@article{yang2024qwen2technicalreport,
  author={Yang, An and others},
  title={{Qwen2} Technical Report},
  journal={arXiv preprint arXiv:2407.10671},
  year={2024},
  url={https://arxiv.org/abs/2407.10671}
}

\end{document}